\documentclass[10pt]{article}
\usepackage[letterpaper,margin=0.85in]{geometry}
\usepackage[T1]{fontenc}
\usepackage[utf8]{inputenc}
\usepackage{lmodern}
\usepackage{amsmath,amssymb,amsthm,booktabs,graphicx,xcolor}
\usepackage[round,authoryear]{natbib}
\usepackage[colorlinks=true,linkcolor=blue!60!black,citecolor=blue!60!black,urlcolor=blue!60!black]{hyperref}
\hypersetup{
  pdftitle={Isothermal Policy Gradients: Eliminating Cross-Task Mode-Sharpening Collapse in Continual LLM Self-Improvement},
  pdfauthor={Zixin Jia, Huixuan Liang, Chengzhu Zhang}
}

\newtheorem{theorem}{Theorem}

\newtheorem{remark}[theorem]{Remark}

\newcommand{\E}{\mathbb{E}}
\newcommand{\R}{\mathbb{R}}
\newcommand{\Var}{\operatorname{Var}}
\newcommand{\KL}{D_{\mathrm{KL}}}
\newcommand{\lipg}{\textup{\textsf{L-IPG}}}
\newcommand{\gipg}{\textup{\textsf{G-IPG}}}
\newcommand{\grpo}{\textup{\textsf{GRPO}}}
\newcommand{\grpokl}{\textup{\textsf{GRPO+KL}}}
\newcommand{\grpoent}{\textup{\textsf{GRPO+Ent}}}
\newcommand{\lipgkl}{\textup{\textsf{L-IPG+KL}}}
\newcommand{\lipglate}{\textup{\textsf{L-IPG-Late}}}
\newcommand{\lipgones}{\textup{\textsf{L-IPG-1S}}}

\title{\textbf{Isothermal Policy Gradients: Eliminating Cross-Task Mode-Sharpening Collapse in Continual LLM Self-Improvement}}

\author{%
  \begin{tabular}{@{}c@{\hspace{4em}}c@{\hspace{4em}}c@{}}
    Zixin Jia & Huixuan Liang & Chengzhu Zhang\textsuperscript{*}\\[-1pt]
    \normalsize Peking University & \normalsize Tongji University & \normalsize Independent Researcher
  \end{tabular}\\[2pt]
  \small\textsuperscript{*}Corresponding author: \href{mailto:chase.z.zhang@gmail.com}{\texttt{chase.z.zhang@gmail.com}}%
  \quad \textit{Alma mater:} Central University of Finance and Economics\\[-2pt]
  \small Code and data: \url{https://github.com/ChaseZhang-ai/isothermal-policy-gradient}%
}
\date{}

\begin{document}
\maketitle

\begin{abstract}
Reinforcement learning with verifiable rewards (RLVR), such as Group Relative Policy Optimization (\grpo{}), enables large language models (LLMs) to self-improve on individual reasoning domains, yet sequential RLVR across multiple domains still suffers from severe catastrophic forgetting and out-of-distribution (OOD) exploration collapse. We uncover a fundamental geometric mechanism behind this failure: across four models spanning 1.5B--7B parameters and two architecture families (\texttt{Qwen2.5} and \texttt{Llama-3.2}), exact fixed-prefix token-level entropy gradients $e_{\mathcal{T}} = \nabla_\theta \bar{H}_{\mathcal{T}}(\theta \mid \theta_t)|_{\theta=\theta_t}$ align strongly across completely unrelated domains (arithmetic search, grade-school math, science QA, and Python coding), forming a \emph{depth-amplified, domain-invariant mode-sharpening cone} whose cross-domain cosine similarity increases $1.05\times$--$2.63\times$ from early to late transformer layers and reaches $+0.668$ in the final RMSNorm (global random-advantage controls range from $-0.132$ to $+0.019$). We derive a shared radial component from a logit-variance identity ($\partial H / \partial \alpha = -\Var_{\pi}(z) \le 0$) and characterize first-order cross-task entropy spillover under policy-gradient updates. To remove its shared component without replay data, a reference policy, or an entropy weight, we introduce \textbf{Layer-Wise Isothermal Policy Gradients (\lipg{})}, which applies exact two-sided orthogonal projection of each layer's policy gradient onto the tangent space of its iso-entropy manifold ($\langle d_t^{(\ell),\,\text{\lipg{}}}, e_t^{(\ell)} \rangle = 0$). For the ideal projection under a raw gradient step, we prove zero first-order conditional entropy drift, descent of the empirical policy-gradient loss for a nonzero projected gradient, scale equivariance, and a stronger layer-wise cancellation condition than global projection. On a 3-task continual self-improvement benchmark (Countdown-3 $\to$ GSM8K $\to$ ARC-Challenge) with an unseen MBPP coding probe, \lipg{} outperforms standard \grpo{} by \textbf{+9.44~pp} ($95\%$ CI $[+7.19, +11.75]$) on \texttt{Qwen2.5-1.5B}, \textbf{+9.77~pp} ($[+7.03, +12.50]$) on \texttt{Qwen2.5-3B}, and \textbf{+5.24~pp} ($[+3.29, +7.26]$) on \texttt{Llama-3.2-3B}, while also outperforming KL-regularized \grpo{} by \textbf{+6.09 to +8.46~pp} across all three models without using a reference policy in the training objective.
\end{abstract}

\section{Introduction}
\label{sec:intro}

A central aspiration of modern artificial intelligence is \emph{continual self-improvement}: enabling a large language model (LLM) to autonomously master a sequence of verifiable reasoning domains---such as symbolic search, mathematical problem solving, scientific reasoning, and programming---while retaining previously acquired capabilities and preserving exploration headroom for unseen future tasks. Recent work has shown that on-policy reinforcement learning with verifiable rewards (RLVR), including \grpo{} \citep{shao2024deepseekmath,guo2025deepseekr1}, forgets less than off-policy supervised fine-tuning (SFT) at matched target accuracy \citep{shenfeld2025rlsrazor}. Nevertheless, sequential RLVR across distinct domains still exhibits substantial catastrophic forgetting, cross-domain KL drift, and Pass@$k$ diversity collapse \citep{luo2026rlforgets,yue2025does}.

Existing remedies face a painful stability--plasticity dilemma. Anchoring the policy to a frozen previous checkpoint via a KL penalty (\grpokl{}) curbs forgetting, but requires an additional copy of the model weights and can limit new-task plasticity. Conversely, adding an uncalibrated scalar entropy bonus $+\alpha H(\pi_\theta)$ (\grpoent{}) is notoriously brittle across sequential tasks: because gradient norms and reward variances shift dramatically across domains, a fixed $\alpha$ that prevents collapse on one domain can trigger catastrophic entropy explosion on the next. Hard orthogonal subspace methods such as O-LoRA \citep{wang2023olora} protect prior tasks by zeroing updates in prior subspaces, but restrict positive transfer across shared reasoning primitives.

In this paper, we take a mechanistic approach and ask: \emph{Why does a policy-gradient update trained solely on Task $A$ collapse entropy and degrade exploration on an unrelated Task $B$?} We discover that the culprit is a remarkably structured, architecture-wide geometric phenomenon:
\begin{itemize}
    \item \textbf{Mechanistic Discovery (Depth-Amplified Mode-Sharpening Cone).} Across four open-weight LLMs spanning 1.5B--7B parameters and two distinct architecture families (\texttt{Qwen2.5-1.5B/3B/7B-Instruct} and \texttt{Llama-3.2-3B-Instruct}), exact fixed-prefix token-level entropy gradients $e_{\mathcal{T}}$ exhibit strong positive cosine alignment across four completely unrelated domains (Countdown-3, GSM8K, ARC-Challenge, and MBPP). Mean alignment is higher in the second half of the network, rising $1.05\times$--$2.63\times$ from early to late transformer blocks. Final-norm alignment reaches $+0.668$ in the final RMSNorm of \texttt{Qwen2.5-1.5B} and $+0.344$ in \texttt{Llama-3.2-3B}, whereas random-advantage policy-gradient controls cluster near zero ($-0.132$ to $+0.019$). We prove via a universal \textbf{Radial Logit-Variance Law} (Theorem~\ref{thm:radial}) that scaling the final RMSNorm gain (or unembedding scale) acts as a domain-invariant inverse-temperature multiplier ($\partial H/\partial\alpha = -\Var_\pi(z) \le 0$), directly explaining why mode-sharpening on one domain spills over into unrelated domains (Theorem~\ref{thm:spillover}).
    \item \textbf{Algorithm (\lipg{}: Layer-Wise Isothermal Policy Gradients).} Rather than fighting mode-sharpening with an additive entropy bonus or a memory-heavy KL reference model, we project each transformer layer's policy gradient orthogonally onto the tangent space of its own iso-entropy manifold:
    \[
        d_t^{(\ell),\,\text{\lipg{}}} = d_t^{(\ell)} - \frac{\langle d_t^{(\ell)}, e_t^{(\ell)} \rangle}{\|e_t^{(\ell)}\|_2^2 + \epsilon}\, e_t^{(\ell)}.
    \]
    The \lipg{} update requires no replay buffer, frozen reference policy, or tunable regularization coefficient. For the ideal projection and a raw gradient step, we prove (Theorem~\ref{thm:lipg}) that \lipg{} enforces exact first-order conditional entropy invariance (eliminating both collapse and blow-up), guarantees first-order descent on the empirical policy-gradient loss ($\langle d_t^{\text{\lipg{}}}, d_t \rangle = \sum_\ell \|d_t^{(\ell)}\|_2^2 \sin^2 \phi_\ell \ge 0$), and decouples shared-cone cross-task entropy spillover strictly more effectively than global projection (\gipg{}).
    \item \textbf{Empirical Dominance Across Scales and Families.} On our 3-task sequential RLVR benchmark (Countdown-3 $\to$ GSM8K $\to$ ARC-Challenge) with an unseen MBPP probe, \lipg{} reaches the highest 3-task average Pass@1 on all three models: \textbf{59.28\%} vs.\ 49.84\% (\grpo{}, \textbf{+9.44~pp}, 95\% CI $[+7.19, +11.75]$) and 53.19\% (\grpokl{}, \textbf{+6.09~pp}, $[+3.45, +8.72]$) on \texttt{Qwen2.5-1.5B}; \textbf{54.95\%} vs.\ 45.18\% (\grpo{}, \textbf{+9.77~pp}) and 46.48\% (\grpokl{}, \textbf{+8.46~pp}) on \texttt{Qwen2.5-3B}; and \textbf{61.23\%} vs.\ 55.99\% (\grpo{}, \textbf{+5.24~pp}) and 55.05\% (\grpokl{}, \textbf{+6.18~pp}) on \texttt{Llama-3.2-3B}. On unseen MBPP, \lipg{} keeps entropy near the base value and reduces KL drift by $2.4\times$--$7.9\times$ vs.\ \grpo{} on both 3B models.
    \item \textbf{Comprehensive Ablations \& Transparent Boundary Analysis.} An 8-method ablation study on \texttt{Qwen2.5-1.5B} isolates every design choice: layer-wise projection outperforms global projection by +4.88~pp ($[+2.80, +7.03]$); two-sided projection prevents the catastrophic entropy blow-up of one-sided projection (59.28\% vs.\ 38.96\%) and additive entropy bonuses (24.19\%); full-depth projection prevents early-to-late drift leakage seen in late-layer-only projection (46.97\%); and combining \lipg{} with KL anchoring (\lipgkl{}) achieves the highest overall Pass@8 (86.72\%) and lowest OOD KL drift (0.016). Under reverse task order (ARC $\to$ GSM8K $\to$ Countdown-3), \lipg{} achieves +3.03~pp positive backward transfer vs.\ $-3.47$~pp forgetting for \grpo{} (+6.49~pp swing, $[+3.22, +10.06]$) and +6.25~pp higher Pass@8, while revealing an instructive trade-off on final-task single-sample sharpening.
\end{itemize}

\section{Related Work}
\label{sec:related}

\paragraph{Self-Improvement and RLVR for Reasoning.}
Iterative self-training methods such as STaR \citep{zelikman2022star} and ReST-EM \citep{singh2024restem} reinforce verified model-generated rationales via filtered supervised updates, while online RLVR algorithms such as \grpo{} \citep{shao2024deepseekmath,guo2025deepseekr1} and Dr.\ GRPO \citep{liu2025understanding} optimize group-normalized relative advantages. Recent analyses highlight that single-task RLVR often sharpens Pass@1 at the expense of Pass@$k$ diversity \citep{yue2025does,cui2025entropy}, motivating single-task exploration methods such as Pass@$k$ training \citep{chen2025passk}. Our work extends this inquiry to the \emph{continual} multi-task setting, uncovering the cross-domain geometric mechanism that couples within-task sharpening to cross-task forgetting and OOD collapse.

\paragraph{Continual Post-Training and Catastrophic Forgetting.}
Classical continual learning mitigates forgetting via parameter-importance penalties such as EWC \citep{kirkpatrick2017ewc}, episodic gradient projection such as GEM \citep{lopezpaz2017gem}, or orthogonal low-rank subspaces such as O-LoRA \citep{wang2023olora}. In LLM post-training, \citet{shenfeld2025rlsrazor} showed that on-policy RL forgets less than SFT due to implicit KL minimization, while \citet{shenfeld2026sdft} and \citet{zhao2026opsd} explored on-policy self-distillation (SDFT/OPSD) using demonstration-conditioned teachers. However, \citet{luo2026rlforgets} demonstrated that sequential RLVR still forgets across domains because standard KL penalties constrain current-task rather than prior-task drift. Unlike EWC, GEM, or CPO---which require storing prior-task Fisher matrices, episodic replay buffers, or reference checkpoints---\lipg{} is completely replay-free and reference-free, removing the cross-domain mode-sharpening component directly from the current-task gradient.

\paragraph{Gradient Surgery and Geometric Projection.}
Projecting conflicting gradients onto orthogonal subspaces is a well-established tool in multi-task learning \citep{yu2020pcgrad} and episodic continual learning \citep{lopezpaz2017gem}. Those methods project gradients between pairs of \emph{task losses}, requiring simultaneous access to multiple tasks or stored replay examples. In contrast, \lipg{} projects a single task's policy gradient orthogonally to its \emph{own exact token-level entropy gradient} at every transformer layer, exploiting the shared cross-domain mode-sharpening cone without any access to past or future task data.

\section{The Cross-Task Mode-Sharpening Mechanism}
\label{sec:mechanism}

Consider an autoregressive language model $\pi_\theta(y \mid x) = \prod_{s=1}^{|y|} \pi_\theta(y_s \mid y_{<s}, x)$ parameterized by $\theta = (\theta^{(1)}, \dots, \theta^{(M)})$ partitioned into layer groups $\ell \in \{1, \dots, M\}$ (embeddings, transformer blocks, final RMSNorm, and unembedding head). At parameter state $\theta_t$, for any task distribution $\mathcal{T}$, define the \textbf{fixed-prefix conditional token-level entropy} and its exact gradient evaluated at $\theta = \theta_t$:
\begin{equation}
    \bar{H}_{\mathcal{T}}(\theta \mid \theta_t) := \E_{x \sim \mathcal{T},\, y \sim \pi_{\theta_t}(\cdot|x)}\!\left[\frac{1}{|y|}\sum_{s=1}^{|y|} H\!\big(\pi_\theta(\cdot \mid y_{<s}, x)\big)\right],
    \qquad
    e_{\mathcal{T}} := \left.\nabla_\theta \bar{H}_{\mathcal{T}}(\theta \mid \theta_t)\right|_{\theta = \theta_t},
    \label{eq:ent_grad}
\end{equation}
where $H(p) = -\sum_{v \in \mathcal{V}} p_v \log p_v$ is the Shannon entropy over vocabulary $\mathcal{V}$. Holding the rollout distribution $\pi_{\theta_t}(\cdot|x)$ fixed while differentiating through the per-token logit distributions $\pi_\theta(\cdot \mid y_{<s}, x)$ yields a low-variance analytical token-level entropy gradient per rollout (in contrast to high-variance sequence-level REINFORCE estimators). Note that the full on-policy trajectory entropy $\bar{H}_{\mathcal{T}}(\theta \mid \theta)$ differs from $\bar{H}_{\mathcal{T}}(\theta \mid \theta_t)$ by a prefix-distribution-shift score term $\E[\bar{H}(y)\nabla_\theta \log \pi_\theta(y|x)]$; all theoretical identities below are exact for the conditional functional $\bar{H}_{\mathcal{T}}(\theta \mid \theta_t)$.

\subsection{Theoretical Analysis}

Why should the conditional entropy gradients $e_{\mathcal{T}_1}$ and $e_{\mathcal{T}_2}$ of two completely unrelated domains---say, arithmetic search and Python coding---align in a billion-dimensional parameter space? Our first theorem identifies a common radial component of the final-norm gradients.

\begin{theorem}[Radial Logit-Variance Law]
\label{thm:radial}
Let $z \in \R^{|\mathcal{V}|}$ be the pre-softmax logit vector at any token position, and consider a radial scaling $z(\alpha) = \alpha z$ with $\alpha > 0$ and $\pi_\alpha(v) = \mathrm{softmax}(\alpha z)_v$. In a pre-norm transformer with a bias-free unembedding head $z = W_U(\mathrm{RMSNorm}(h) \odot w_{\mathrm{norm}})$, this scaling is induced identically for every token and domain by scaling the final RMSNorm gain $w_{\mathrm{norm}} \mapsto \alpha w_{\mathrm{norm}}$ (or by scaling $W_U \mapsto \alpha W_U$ with the hidden state fixed). At $\alpha = 1$:
\begin{equation}
    \left.\frac{\partial H(\pi_\alpha)}{\partial \alpha}\right|_{\alpha=1} = -\Var_{v \sim \pi_1}(z_v) \le 0,
    \label{eq:radial}
\end{equation}
with strict inequality whenever $\pi_1$ is non-uniform on its support. Consequently, for any two domains $\mathcal{T}_1, \mathcal{T}_2$ with positive expected logit variance, the radial component of $e_{\mathcal{T}_1}^{\mathrm{norm}}$ and $e_{\mathcal{T}_2}^{\mathrm{norm}}$ points in the \emph{exact same} negative radial direction ($-w_{\mathrm{norm}}$), forming a domain-invariant mode-sharpening cone.
\end{theorem}

The complete proof is given in Appendix~\ref{app:proofs}. Intuitively, scaling up the final RMSNorm gain acts as a universal inverse-temperature knob across every token in every domain: regardless of whether the model is solving an algebra equation or writing Python code, increasing the radial logit scale sharpens the softmax distribution and reduces entropy at rate $\Var_\pi(z)$.

\begin{theorem}[Cross-Task First-Order Entropy-Spillover Law]
\label{thm:spillover}
Assume $\bar{H}_{\mathcal{T}_j}(\cdot \mid \theta_t)$ is $C^2$-smooth in a neighborhood of $\theta_t$, and suppose the model takes a policy-gradient descent step $\theta_{t+1} = \theta_t - \eta d_k$ on task $\mathcal{T}_k$ (where $d_k = \nabla_\theta \mathcal{L}_{\mathrm{PG}, k}$ so $-d_k$ ascends the empirical policy-gradient surrogate). Let $\mathcal{L}_+ = \{\ell \in \{1,\dots,M\} : \|e_k^{(\ell)}\|_2 > 0\}$ denote the layers with nonzero task-$\mathcal{T}_k$ entropy gradient, and decompose $e_j^{(\ell)} = \rho_{jk}^{(\ell)} \frac{\|e_j^{(\ell)}\|_2}{\|e_k^{(\ell)}\|_2} e_k^{(\ell)} + e_{j\perp k}^{(\ell)}$ for $\ell \in \mathcal{L}_+$, where $\rho_{jk}^{(\ell)} = \cos(e_j^{(\ell)}, e_k^{(\ell)})$ when $e_j^{(\ell)}\ne0$ and zero otherwise. Then the first-order change in conditional entropy on an arbitrary other task $\mathcal{T}_j$ (prior or unseen) is
\begin{equation}
    \Delta \bar{H}_{\mathcal{T}_j}
    := \bar{H}_{\mathcal{T}_j}(\theta_{t+1} \mid \theta_t) - \bar{H}_{\mathcal{T}_j}(\theta_t \mid \theta_t)
    = -\eta \sum_{\ell \in \mathcal{L}_+} \left(
        \rho_{jk}^{(\ell)} \frac{\|e_j^{(\ell)}\|_2}{\|e_k^{(\ell)}\|_2} \langle d_k^{(\ell)}, e_k^{(\ell)} \rangle
        + \langle d_k^{(\ell)}, e_{j\perp k}^{(\ell)} \rangle
      \right)
      - \eta \sum_{\ell \notin \mathcal{L}_+} \langle d_k^{(\ell)}, e_j^{(\ell)} \rangle
      + O(\eta^2).
    \label{eq:spillover}
\end{equation}
Whenever $\rho_{jk}^{(\ell)} > 0$ (shared mode-sharpening cone) and standard RLVR sharpens task $\mathcal{T}_k$ ($\langle d_k^{(\ell)}, e_k^{(\ell)} \rangle > 0$), the shared-cone term in \eqref{eq:spillover} is strictly negative. The remaining terms can offset it, so the sign of the net entropy change also depends on the orthogonal components.
\end{theorem}

\begin{remark}[Connection to Pass@$k$ Exploration]
\label{rem:passk}
Informally, the per-token perplexity $\exp(\bar{H}_{\mathcal{T}_j})$ measures the effective branching factor of next-token choices on task $\mathcal{T}_j$. When cross-task spillover drives $\bar{H}_{\mathcal{T}_j} \to 0$, $k$ independent rollouts collapse toward identical trajectories, eroding multi-sample Pass@$k$ exploration headroom on both prior and unseen future tasks.
\end{remark}

\subsection{Empirical Verification Across Four Models and Four Domains}
\label{sec:exp1}

To test Theorems~\ref{thm:radial} and~\ref{thm:spillover}, we run a controlled mechanistic diagnostic (Experiment~1) on four open-weight instruction-tuned LLMs spanning 1.5B to 7B parameters and two architecture families: \texttt{Qwen2.5-1.5B-Instruct}, \texttt{Qwen2.5-3B-Instruct}, \texttt{Qwen2.5-7B-Instruct} \citep{qwen2025qwen25}, and \texttt{Llama-3.2-3B-Instruct} \citep{dubey2024llama3}. For each model, we sample on-policy rollouts on $48$ prompts from each of four distinct domains---Countdown-3 (symbolic arithmetic search), GSM8K (grade-school math, \citealp{cobbe2021gsm8k}), ARC-Challenge (science QA, \citealp{clark2018arc}), and MBPP (Python programming, \citealp{austin2021mbpp})---and compute exact \texttt{float64} pairwise cross-domain cosine similarities of $e_{\mathcal{T}}^{(\ell)}$ across all transformer layers and the final RMSNorm, alongside a zero-mean random-advantage policy-gradient control $g_{\mathcal{T}}^{\mathrm{rand}}$.

\begin{table}[t]
\centering
\caption{\textbf{Cross-domain mode-sharpening alignment across 4 models and 4 distinct domains} (Countdown-3, GSM8K, ARC, MBPP). All cosines are exact \texttt{float64} means over all 6 distinct domain pairs. Across all 4 models, late transformer layers exhibit $1.05\times$--$2.63\times$ higher cross-domain entropy alignment than early layers, while random-advantage controls cluster near zero. Theorem~\ref{thm:radial} holds numerically to $\le 6.7\times 10^{-3}$ relative error across all 16 model--domain cells.}
\label{tab:exp1}
\resizebox{\textwidth}{!}{%
\begin{tabular}{lcccccc}
\toprule
\textbf{Model} & \textbf{Global $\cos(e_i, e_j)$} & \textbf{Ctrl $\cos(g^{\mathrm{rand}})$} & \textbf{Early Half} & \textbf{Late Half} & \textbf{Last Layer} & \textbf{Final Norm} \\
\midrule
\texttt{Qwen2.5-1.5B-Instruct} & $+0.2759$ & $-0.0465$ & $+0.1970$ & $+0.3452$ & $+0.4396$ & $+0.6676$ \\
\texttt{Qwen2.5-3B-Instruct}   & $+0.1292$ & $-0.1318$ & $+0.0711$ & $+0.1526$ & $+0.1522$ & $+0.1931$ \\
\texttt{Qwen2.5-7B-Instruct}   & $+0.0818$ & $-0.0074$ & $+0.0553$ & $+0.1452$ & $+0.2023$ & $-0.0077$ \\
\texttt{Llama-3.2-3B-Instruct} & $+0.2381$ & $+0.0185$ & $+0.1822$ & $+0.1909$ & $+0.2323$ & $+0.3441$ \\
\bottomrule
\end{tabular}}
\end{table}

\begin{figure}[t]
\centering
\includegraphics[width=\textwidth]{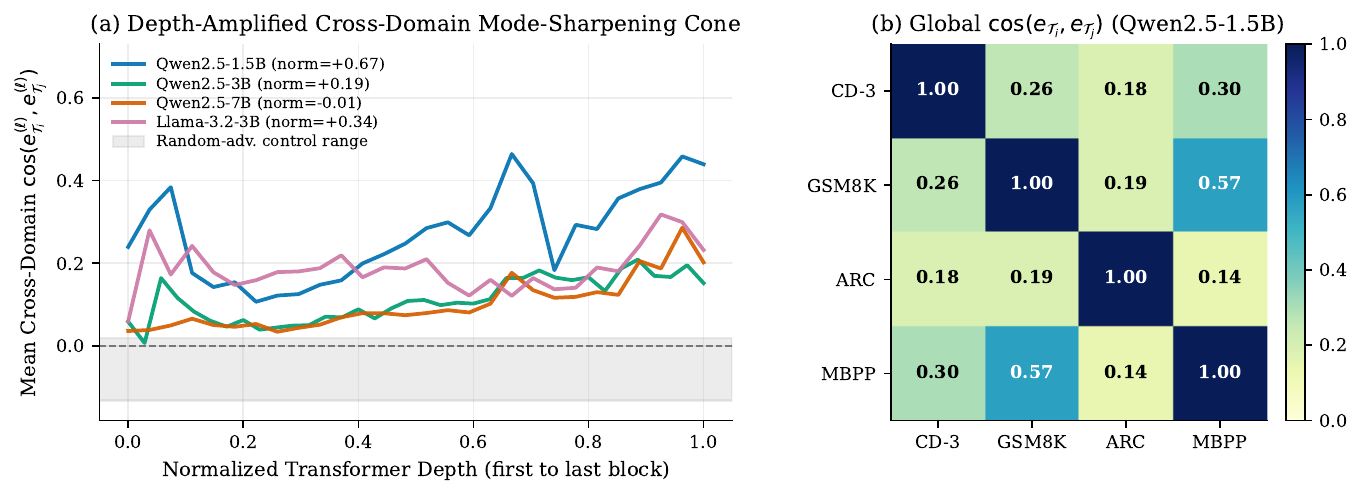}
\caption{\textbf{Empirical verification of the Depth-Amplified Cross-Domain Mode-Sharpening Cone.} \textbf{(a)} Mean pairwise cross-domain cosine similarity of layer-wise entropy gradients $e_{\mathcal{T}}^{(\ell)}$ across four unrelated domains (Countdown-3, GSM8K, ARC, MBPP) vs.\ block depth, normalized from the first to the last block. The band spans global random-advantage controls. Layer-wise values fluctuate, with a higher late-half mean in each model. \textbf{(b)} Full $4\times 4$ global cross-domain cosine matrix on \texttt{Qwen2.5-1.5B-Instruct}.}
\label{fig:depth_cone}
\end{figure}

Table~\ref{tab:exp1} and Figure~\ref{fig:depth_cone} confirm three key predictions:
\begin{enumerate}
    \item \textbf{Radial identity.} We compare the derivative at $\alpha=1$ with $-\Var_\pi(z)$ using central differences with step $10^{-3}$ on up to eight nonempty rollouts per model--domain cell. Across 16 cells, the maximum relative error per cell ranges from $3.47\times10^{-5}$ to $6.67\times10^{-3}$.
    \item \textbf{Cross-domain alignment.} The global cosine averaged over six pairs is positive for each model ($+0.082$ to $+0.276$). Individual pairs can have negative cosines. The random-advantage means range from $-0.132$ to $+0.019$.
    \item \textbf{Depth and logit variance.} The ratio of late-half to early-half mean alignment ranges from $1.05$ to $2.63$. The mean logit variance across the four domains is $1.31$ for \texttt{Qwen2.5-1.5B} and $1.75$ for \texttt{Llama-3.2-3B}, with final-norm cosines $+0.668$ and $+0.344$. For \texttt{Qwen2.5-7B} (ARC $\bar{H}=0.0745$, $\Var_\pi(z)=0.0653$), the last block has cosine $+0.202$ and the final norm $-0.008$. The shared radial component alone does not determine the cosine of the full gradients.
\end{enumerate}

\section{Layer-Wise Isothermal Policy Gradients (\lipg{})}
\label{sec:method}

Theorem~\ref{thm:spillover} reveals a direct geometric remedy: the entire shared-cone cross-task entropy spillover term in \eqref{eq:spillover},
\[
    -\eta \sum_{\ell \in \mathcal{L}_+} \rho_{jk}^{(\ell)} \frac{\|e_j^{(\ell)}\|_2}{\|e_k^{(\ell)}\|_2} \langle d_k^{(\ell)}, e_k^{(\ell)} \rangle,
\]
vanishes \emph{identically} if we enforce $\langle d_k^{(\ell)}, e_k^{(\ell)} \rangle = 0$ at every layer group $\ell$.

\subsection{Algorithm}
Given a batch of $B$ prompts and $G$ on-policy rollouts $\{y_{i,g}\}_{g=1}^G \sim \pi_\theta(\cdot \mid x_i)$ with group-normalized advantages $A_{i,g} = (r_{i,g} - \bar{r}_i)/(\sigma_i + 10^{-6})$, standard \grpo{} computes the policy-gradient descent vector $d_t = \nabla_\theta \mathcal{L}_{\mathrm{PG}}(\theta)$, where
\begin{equation}
    \mathcal{L}_{\mathrm{PG}}(\theta) = -\frac{1}{|M|} \sum_{i=1}^B \sum_{g=1}^G \sum_{s \in M_{i,g}} A_{i,g} \log \pi_\theta(y_{i,g,s} \mid y_{i,g,<s}, x_i).
    \label{eq:grpo}
\end{equation}
Here $M_{i,g}$ excludes padding and end-of-sequence tokens, and $|M|=\sum_{i,g}|M_{i,g}|$. On the same batch, \lipg{} computes the exact fixed-prefix token-level entropy gradient $e_t = \nabla_\theta \bar{H}_t(\theta \mid \theta_t)|_{\theta=\theta_t}$ and projects each layer group $\ell \in \{1, \dots, M\}$ onto the orthogonal complement of $e_t^{(\ell)}$:
\begin{equation}
    d_t^{(\ell),\,\text{\lipg{}}} = d_t^{(\ell)} - \frac{\langle d_t^{(\ell)}, e_t^{(\ell)} \rangle}{\|e_t^{(\ell)}\|_2^2 + \epsilon}\, e_t^{(\ell)},
    \label{eq:lipg}
\end{equation}
with $\epsilon = 10^{-12}$ and dot products accumulated in \texttt{float64}. Crucially, \eqref{eq:lipg} is \textbf{two-sided}: it removes \emph{both} entropy-collapsing components ($\langle d_t^{(\ell)}, e_t^{(\ell)} \rangle > 0$) and entropy-inflating components ($\langle d_t^{(\ell)}, e_t^{(\ell)} \rangle < 0$), up to numerical tolerance. The implementation skips groups when either squared gradient norm is at most $10^{-12}$. The exact identities below concern the limiting projection before AdamW.

\begin{figure}[t]
\centering
\fbox{\begin{minipage}{0.95\textwidth}
\small
\textbf{Algorithm 1: Layer-Wise Isothermal Policy Gradient (\lipg{})}\\[2pt]
\textbf{Input:} Policy $\pi_\theta$ partitioned into layer groups $\{\theta^{(\ell)}\}_{\ell=1}^M$, task stream $\mathcal{T}_1,\dots,\mathcal{T}_K$, learning rate $\eta$.
\begin{enumerate}
  \item \textbf{For} each task $\mathcal{T}_k$ and step $t = 1, \dots, S$:
  \item \quad Sample $B$ prompts $\{x_i\} \sim \mathcal{T}_k$ and $G$ on-policy rollouts $\{y_{i,g}\} \sim \pi_\theta(\cdot \mid x_i)$.
  \item \quad Compute rewards $r_{i,g}$ and group-normalized advantages $A_{i,g}$. Skip the update if all vanish.
  \item \quad Compute exact conditional token-level entropy gradient $e_t \leftarrow \nabla_\theta \bar{H}_t(\theta \mid \theta_t)|_{\theta=\theta_t}$ on $\{y_{i,g}\}$.
  \item \quad Compute \grpo{} policy gradient $d_t \leftarrow \nabla_\theta \mathcal{L}_{\mathrm{PG}}(\theta)$ on $\{y_{i,g}\}$ (optionally $+\beta\nabla_\theta \KL$ for \lipgkl{}).
  \item \quad \textbf{For} each layer group $\ell = 1, \dots, M$: \quad $d_t^{(\ell)} \leftarrow d_t^{(\ell)} - \dfrac{\langle d_t^{(\ell)}, e_t^{(\ell)} \rangle}{\|e_t^{(\ell)}\|_2^2 + 10^{-12}}\, e_t^{(\ell)}$ \hfill\textit{(\texttt{float64}, two-sided)}
  \item \quad Clip global gradient norm to $1.0$ and update $\theta \leftarrow \mathrm{AdamW}(\theta, d_t, \eta)$.
\end{enumerate}
\end{minipage}}
\end{figure}

\subsection{Theoretical Properties}

\begin{theorem}[Properties of Layer-Wise Isothermal Policy Gradients]
\label{thm:lipg}
At step $t$ on task $\mathcal{T}_k$, let $d_t^{\text{\lipg{}}}$ be defined by \eqref{eq:lipg} (with $\epsilon \to 0^+$ on all layers $\ell \in \mathcal{L}_+$ where $\|e_t^{(\ell)}\|_2 > 0$), and let $\phi_\ell \in [0, \pi]$ denote the angle between $d_t^{(\ell)}$ and $e_t^{(\ell)}$. Under a raw gradient step $\Delta\theta = -\eta d_t^{\text{\lipg{}}}$, the following four properties hold simultaneously:
\begin{enumerate}
    \item \textbf{Exact First-Order Conditional Isothermal Invariance:} $\langle d_t^{\text{\lipg{}}}, e_t \rangle = \sum_{\ell=1}^M \langle d_t^{(\ell),\,\text{\lipg{}}}, e_t^{(\ell)} \rangle = 0$, so $\Delta \bar{H}_{\mathcal{T}_k} = O(\eta^2)$ (eliminating both first-order conditional entropy collapse and blow-up).
    \item \textbf{First-Order Descent on Empirical Policy-Gradient Loss:}
    \[
        \langle d_t^{\text{\lipg{}}}, d_t \rangle = \sum_{\ell \in \mathcal{L}_+} \|d_t^{(\ell)}\|_2^2 \sin^2 \phi_\ell + \sum_{\ell \notin \mathcal{L}_+} \|d_t^{(\ell)}\|_2^2 \ge 0,
    \]
    with strict positivity whenever $d_t^{(\ell)}$ is not collinear with $e_t^{(\ell)}$ at some layer $\ell$ (i.e., whenever the batch policy update is not pure mode-sharpening).
    \item \textbf{Scale equivariance:} For any positive policy-gradient scaling $c > 0$, $(c d_t)^{\text{\lipg{}}} = c\, d_t^{\text{\lipg{}}}$, whereas an additive bonus $d_t - \alpha e_t$ changes its effective regularization strength by $1/c$.
    \item \textbf{Strict Shared-Cone Decoupling Over Global Projection:} For any other task $\mathcal{T}_j$, the entire shared-cone spillover term in Theorem~\ref{thm:spillover} vanishes identically under \lipg{} ($\sum_{\ell \in \mathcal{L}_+} w_\ell \langle d_t^{(\ell),\,\text{\lipg{}}}, e_t^{(\ell)} \rangle = 0$, where $w_\ell := \rho_{jk}^{(\ell)} \|e_j^{(\ell)}\|_2 / \|e_t^{(\ell)}\|_2$). In contrast, global projection (\gipg{}) enforces only $\sum_\ell \langle d_t^{(\ell),\,\text{\gipg{}}}, e_t^{(\ell)} \rangle = 0$, allowing opposing early- and late-layer entropy drifts to cancel globally while generically leaking nonzero spillover $\sum_{\ell \in \mathcal{L}_+} w_\ell \langle d_t^{(\ell),\,\text{\gipg{}}}, e_t^{(\ell)} \rangle \ne 0$ whenever the depth weights $w_\ell$ are non-constant across $\ell$.
\end{enumerate}
\end{theorem}

Property~4 shows why layer-wise projection cancels a shared term that can survive global projection when the weights $w_\ell$ vary. This result concerns the projected gradient. It does not establish a general ordering of downstream task performance. Complete proofs are in Appendix~\ref{app:proofs}.

\section{Experiments}
\label{sec:experiments}

\subsection{Experimental Setup}
\paragraph{Continual Self-Improvement Benchmark.}
We construct a 3-task sequential verifiable reasoning benchmark spanning three distinct cognitive domains plus an unseen fourth-modality OOD probe:
\begin{enumerate}
    \item \textbf{Task 1 --- Countdown-3 (Symbolic Search):} Given 3 integers in $[2, 15]$ and a reachable target in $[5, 120]$, synthesize a valid arithmetic expression using $+, -, \times, /$ (exact programmatic verifier).
    \item \textbf{Task 2 --- GSM8K (Math Word Problems):} Multi-step grade-school arithmetic \citep{cobbe2021gsm8k} with numerical verification (absolute tolerance $10^{-4}$).
    \item \textbf{Task 3 --- ARC-Challenge (Science Reasoning):} Grade-school science multiple-choice questions \citep{clark2018arc} with choice verification and a fallback to the last standalone choice letter near the end of the answer.
    \item \textbf{Unseen OOD Probe --- MBPP (Python Coding):} Held out of training. The prompt includes the first example test. A subprocess runs the unit tests with a 1.5-second timeout \citep{austin2021mbpp}. We also measure entropy and KL drift from the base model.
\end{enumerate}

\paragraph{Models, Matched Budgets, and Baselines.}
We evaluate three open-weight models across two architecture families and two parameter scales: \texttt{Qwen2.5-1.5B-Instruct} ($\eta = 10^{-5}$), \texttt{Qwen2.5-3B-Instruct} ($\eta = 3\times 10^{-6}$), and \texttt{Llama-3.2-3B-Instruct} ($\eta = 3\times 10^{-6}$, plus a high-LR $\eta = 10^{-5}$ stress test in Section~\ref{sec:reverse}). Every method trains in full-parameter BF16 with AdamW (weight decay $0.01$, gradient clip $1.0$) for a single training run (seed $42$) under a \textbf{strictly matched training rollout budget}: $50$ rollout batches per task ($150$ total), $B=8$ prompts $\times$ $G=8$ rollouts $= 64$ rollouts/batch ($9{,}600$ total training rollouts per continual run, max $256$ new tokens, $T=0.9$, $p=0.95$). We compare: (i) \textbf{\grpo{}} (unconstrained on-policy \grpo{}), (ii) \textbf{\grpokl{}} (\grpo{} with a $k_3$-style KL penalty; \citealp{schulman2020approximating}; $\beta=0.04$, anchored to $\pi_{t-1}$ at each task boundary), (iii) \textbf{\grpoent{}} (additive entropy bonus $\alpha=0.01$), (iv) \textbf{\lipg{}} (ours, no penalty weight or training reference), and (v) \textbf{\lipgkl{}} (combining \lipg{} with $\beta=0.04$), plus three structural ablations (\textbf{\gipg{}}, \textbf{\lipgones{}}, \textbf{\lipglate{}}).

\paragraph{Evaluation Metrics and Uncertainty Quantification.}
At four checkpoints (\texttt{Base}, \texttt{After T1}, \texttt{After T2}, \texttt{After T3}), we evaluate $128$ held-out test prompts per task with $k=8$ sampled rollouts/prompt ($T=0.8$, $p=0.95$; $1{,}024$ generations/task/checkpoint). We report:
\begin{itemize}
    \item \textbf{ACC@1 / ACC@8:} Final 3-task average Pass@1 and Pass@8 after Task~3.
    \item \textbf{BWT@1:} Backward transfer $\frac{1}{2}\big[(R_{3,1} - R_{1,1}) + (R_{3,2} - R_{2,2})\big]$ in percentage points (pp); positive values indicate an average gain on earlier tasks.
    \item \textbf{OOD Retention:} Unseen MBPP Pass@1, Pass@8, token entropy $H$, and forward KL drift $\KL(\pi_\theta \| \pi_{\mathrm{base}})$.
    \item \textbf{Statistical Inference:} Paired prompt-level stratified bootstrap 95\% confidence intervals ($B = 10{,}000$, seed \texttt{20261212}) computed directly from saved per-prompt correctness counts (capturing prompt-level evaluation uncertainty for the single training seed per configuration).
\end{itemize}
The tables use the archived task rates and the summaries in \texttt{formal\_results.json}, with half-up rounding for display. Paired differences use the per-prompt counts before rounding.

\subsection{Main Continual Self-Improvement Results Across Three Models}
\label{sec:main_results}

\begin{table}[t]
\centering
\caption{\textbf{Main 3-task continual self-improvement results across 3 models and 2 architecture families} (Countdown-3 $\to$ GSM8K $\to$ ARC-Challenge, unseen OOD probe: MBPP). Evaluated after Task~3 on 128 held-out prompts/task ($k=8$). Best value per model block in \textbf{bold} (for MBPP $H$, bold denotes closest to Base entropy; for MBPP KL, bold denotes lowest non-Base drift). \lipg{} achieves the highest 3-task average Pass@1 on all three models without a reference term in its training objective.}
\label{tab:main}
\resizebox{\textwidth}{!}{%
\begin{tabular}{llcccccccc}
\toprule
\textbf{Model} & \textbf{Method} & \textbf{CD-3} & \textbf{GSM8K} & \textbf{ARC} & \textbf{ACC@1} & \textbf{ACC@8} & \textbf{BWT@1} & \textbf{MBPP} & \textbf{MBPP} \\
 & & \small{P@1 / P@8} & \small{P@1 / P@8} & \small{P@1 / P@8} & \small{(\%)} & \small{(\%)} & \small{(pp)} & \small{P@1 / P@8} & \small{$H$ / KL} \\
\midrule
\texttt{Qwen2.5-1.5B} & Base & 4.5 / 27.3 & 40.3 / 73.4 & 72.9 / 85.9 & 39.26 & 62.24 & --- & 38.2 / 69.5 & 0.56 / 0.000 \\
($\eta=10^{-5}$) & \grpo{} & 9.1 / 37.5 & \textbf{63.6} / 87.5 & 76.9 / 80.5 & 49.84 & 68.49 & $-9.23$ & 41.1 / 67.2 & 0.35 / 0.038 \\
 & \grpoent{} & 0.0 / 0.0 & 0.8 / 3.9 & 71.8 / \textbf{85.9} & 24.19 & 29.95 & $-14.75$ & 14.3 / 39.8 & 1.29 / 7.943 \\
 & \grpokl{} & 23.1 / 77.3 & 59.2 / \textbf{91.4} & 77.3 / \textbf{85.9} & 53.19 & 84.90 & $-0.05$ & \textbf{41.6} / 69.5 & 0.53 / 0.032 \\
 & \textbf{\lipg{} (Ours)} & \textbf{34.6} / 65.6 & 63.3 / 89.1 & \textbf{80.0} / 83.6 & \textbf{59.28} & 79.43 & \textbf{+0.98} & 40.3 / \textbf{70.3} & \textbf{0.54} / 0.079 \\
 & \textbf{\lipgkl{}} & 34.4 / \textbf{89.1} & 58.1 / 88.3 & 77.8 / 82.8 & 56.77 & \textbf{86.72} & $+0.59$ & 39.1 / \textbf{70.3} & 0.59 / \textbf{0.016} \\
\midrule
\texttt{Qwen2.5-3B} & Base & 11.5 / 39.1 & 32.7 / 60.9 & 82.4 / 86.7 & 42.22 & 62.24 & --- & 51.2 / 77.3 & 0.55 / 0.000 \\
($\eta=3{\times}10^{-6}$) & \grpo{} & 30.3 / 78.1 & 33.8 / 68.8 & 71.5 / \textbf{92.2} & 45.18 & 79.69 & $+0.00$ & 50.9 / 80.5 & 0.85 / 0.471 \\
 & \grpokl{} & 23.2 / 66.4 & 35.3 / 66.4 & 81.0 / 89.8 & 46.48 & 74.22 & $+2.69$ & \textbf{52.2} / \textbf{82.8} & 0.79 / 0.460 \\
 & \textbf{\lipg{} (Ours)} & \textbf{35.3} / \textbf{85.2} & \textbf{45.2} / \textbf{77.3} & \textbf{84.4} / 85.9 & \textbf{54.95} & \textbf{82.81} & \textbf{+3.22} & 50.3 / 75.8 & \textbf{0.49} / \textbf{0.060} \\
\midrule
\texttt{Llama-3.2-3B} & Base & 3.2 / 21.9 & 66.8 / 86.7 & 63.4 / 86.7 & 44.47 & 65.10 & --- & 31.3 / 68.8 & 0.62 / 0.000 \\
($\eta=3{\times}10^{-6}$) & \grpo{} & 27.9 / 75.8 & 69.0 / 91.4 & 71.1 / 89.8 & 55.99 & 85.68 & $-0.24$ & 30.8 / 68.8 & \textbf{0.61} / 0.012 \\
 & \grpokl{} & 22.5 / 67.2 & \textbf{69.2} / \textbf{93.0} & \textbf{73.4} / \textbf{90.6} & 55.05 & 83.59 & \textbf{+2.44} & 31.4 / \textbf{70.3} & 0.66 / 0.007 \\
 & \textbf{\lipg{} (Ours)} & \textbf{42.9} / \textbf{86.7} & \textbf{69.2} / 92.2 & 71.6 / 86.7 & \textbf{61.23} & \textbf{88.54} & $-0.15$ & \textbf{33.8} / 68.8 & 0.63 / \textbf{0.005} \\
\bottomrule
\end{tabular}}
\end{table}

\begin{figure}[t]
\centering
\includegraphics[width=\textwidth]{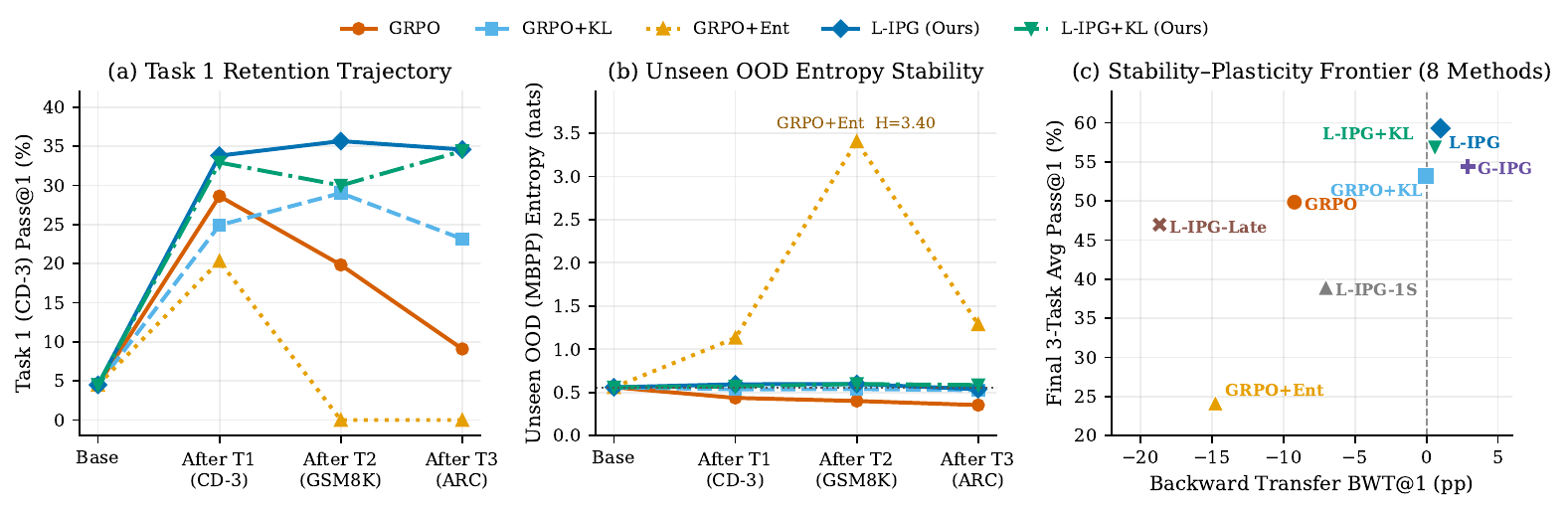}
\caption{\textbf{Continual learning dynamics on \texttt{Qwen2.5-1.5B-Instruct}.} \textbf{(a)} Task~1 (Countdown-3) Pass@1 across sequential tasks: \grpo{} forgets $-19.5$~pp ($28.6\% \to 9.1\%$) and \grpoent{} collapses to $0.0\%$, while \lipg{} exhibits positive backward transfer ($33.8\% \to 34.6\%$). \textbf{(b)} Unseen OOD MBPP entropy: \grpo{} collapses ($0.56 \to 0.35$) and \grpoent{} explodes ($H=3.40$), while \lipg{} stays isothermal ($0.56 \to 0.54$). \textbf{(c)} Stability--plasticity frontier across all 8 methods.}
\label{fig:trajectories}
\end{figure}

\begin{figure}[t]
\centering
\includegraphics[width=\textwidth]{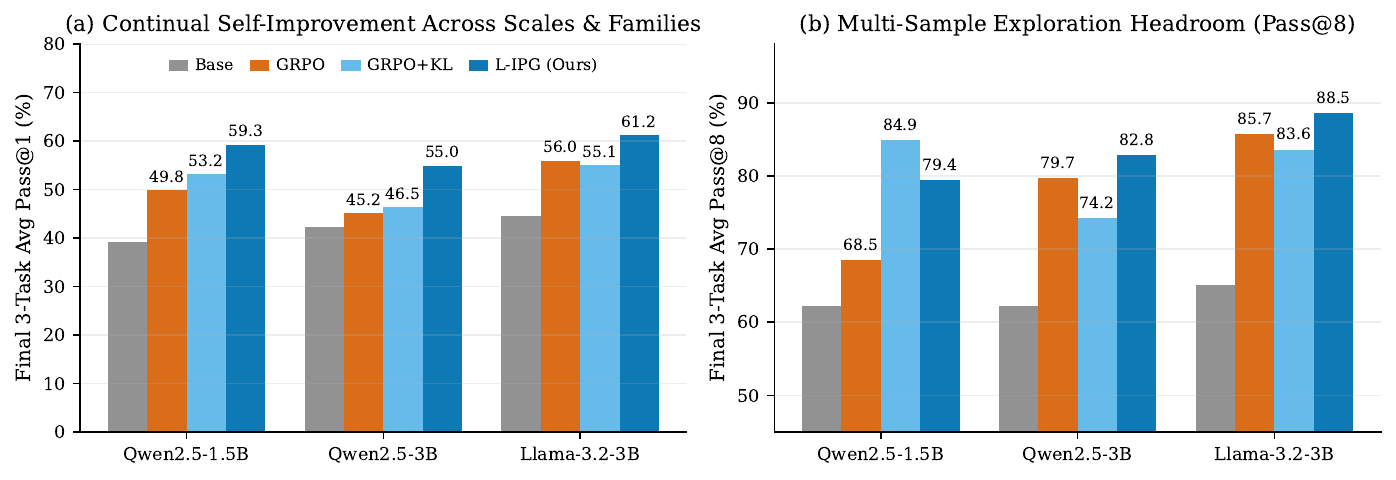}
\caption{\textbf{Multi-scale and cross-family continual self-improvement.} \lipg{} outperforms both \grpo{} and \grpokl{} on 3-task average Pass@1 across all three models (\textbf{+5.24 to +9.77~pp} over \grpo{}; \textbf{+6.09 to +8.46~pp} over \grpokl{}), while achieving the highest Pass@8 on both 3B models.}
\label{fig:multimodel}
\end{figure}

Table~\ref{tab:main} and Figures~\ref{fig:trajectories}--\ref{fig:multimodel} present the main continual self-improvement results. Three findings stand out:

\paragraph{1. \lipg{} sweeps all three models across both families.}
On \texttt{Qwen2.5-1.5B}, \lipg{} reaches \textbf{59.28\%} ACC@1, outperforming \grpo{} by \textbf{+9.44~pp} (95\% CI $[+7.19, +11.75]$) and \grpokl{} by \textbf{+6.09~pp} ($[+3.45, +8.72]$), while turning $-9.23$~pp backward transfer into \textbf{+0.98~pp} positive backward transfer (paired BWT@1 gain \textbf{+10.21~pp}, $[+6.93, +13.53]$). On \texttt{Qwen2.5-3B}, \lipg{} reaches \textbf{54.95\%} ACC@1, beating \grpo{} by \textbf{+9.77~pp} ($[+7.03, +12.50]$) and \grpokl{} by \textbf{+8.46~pp} ($[+6.32, +10.61]$), with \textbf{+3.22~pp} positive BWT@1 and \textbf{82.81\%} ACC@8 (+8.59~pp over \grpokl{}, $[+4.69, +12.50]$). On \texttt{Llama-3.2-3B}, \lipg{} reaches \textbf{61.23\%} ACC@1, beating \grpo{} by \textbf{+5.24~pp} ($[+3.29, +7.26]$) and \grpokl{} by \textbf{+6.18~pp} ($[+4.30, +8.04]$), and achieving the highest ACC@8 (\textbf{88.54\%}, +4.95~pp over \grpokl{}, $[+1.82, +8.07]$).

\paragraph{2. Final Countdown-3 accuracy and entropy instability.}
On \texttt{Qwen2.5-1.5B}, \grpoent{} ($\alpha=0.01$) suffers catastrophic entropy blow-up ($H$ rises to $6.24$ on Countdown-3 and $3.95$ on GSM8K after Task~2), collapsing ACC@1 to $24.19\%$ and OOD MBPP to $14.3\%$. Conversely, \grpokl{} curbs forgetting but has lower final Task~1 accuracy across all three models. Countdown-3 Pass@1 trails \lipg{} by $11.4$~pp on \texttt{Qwen2.5-1.5B}, $12.0$~pp on \texttt{Qwen2.5-3B}, and $20.4$~pp on \texttt{Llama-3.2-3B}. These final-task comparisons reflect both learning and retention.

\paragraph{3. Unseen OOD isothermal stability and KL suppression.}
On the never-trained MBPP coding benchmark, \lipg{} keeps token entropy close to base across all three models ($0.56 \to 0.54$ on \texttt{Qwen2.5-1.5B}, $0.55 \to 0.49$ on \texttt{Qwen2.5-3B}, and $0.62 \to 0.63$ on \texttt{Llama-3.2-3B}), whereas \grpo{} collapses OOD entropy to $0.35$ on \texttt{Qwen2.5-1.5B} and inflates it to $0.85$ with $\KL = 0.471$ on \texttt{Qwen2.5-3B}. Compared with \grpo{}, \lipg{} raises MBPP KL on the 1.5B model ($0.038$ to $0.079$) but cuts it on the two 3B models by \textbf{7.9$\times$} (\texttt{Qwen2.5-3B}: $0.060$ vs.\ $0.471$) and \textbf{2.4$\times$} (\texttt{Llama-3.2-3B}: $0.005$ vs.\ $0.012$).

\subsection{Ablation Study: Isolating Every Component of \lipg{}}
\label{sec:ablations}

\begin{table}[t]
\centering
\caption{\textbf{Component ablation study on \texttt{Qwen2.5-1.5B-Instruct}} (same 3-task sequence and matched $9{,}600$-rollout training budget). Best value per column in \textbf{bold} (for MBPP $H$, closest to Base $0.56$; for MBPP KL, lowest drift). Each ablation of \lipg{} (global, one-sided, or late-layer projection) lowers ACC@1. Adding KL anchoring (\lipgkl{}) further boosts Pass@8 and halves OOD KL drift.}
\label{tab:ablations}
\resizebox{\textwidth}{!}{%
\begin{tabular}{lccccccc}
\toprule
\textbf{Variant} & \textbf{Granularity} & \textbf{Sidedness} & \textbf{ACC@1 (\%)} & \textbf{ACC@8 (\%)} & \textbf{BWT@1 (pp)} & \textbf{MBPP P@1/P@8} & \textbf{MBPP $H$/KL} \\
\midrule
\textbf{\lipg{} (Ours)} & All layers & Two-sided & \textbf{59.28} & 79.43 & $+0.98$ & 40.3 / \textbf{70.3} & \textbf{0.54} / 0.079 \\
\textbf{\lipgkl{}} & All layers + KL & Two-sided & 56.77 & \textbf{86.72} & $+0.59$ & 39.1 / \textbf{70.3} & 0.59 / \textbf{0.016} \\
\gipg{} & Global (1 vec) & Two-sided & 54.39 & 79.43 & \textbf{+2.88} & 37.5 / 68.0 & 0.70 / 0.118 \\
\lipglate{} & Late half only & Two-sided & 46.97 & 64.32 & $-18.65$ & 36.7 / 65.6 & 0.46 / 0.077 \\
\lipgones{} & All layers & One-sided & 38.96 & 74.22 & $-7.03$ & 33.5 / 66.4 & 3.93 / 6.481 \\
\midrule
\grpokl{} & Ref.\ KL ($\beta{=}0.04$) & --- & 53.19 & 84.90 & $-0.05$ & \textbf{41.6} / 69.5 & 0.53 / 0.032 \\
\grpo{} & None & --- & 49.84 & 68.49 & $-9.23$ & 41.1 / 67.2 & 0.35 / 0.038 \\
\grpoent{} & Additive ($\alpha{=}0.01$) & --- & 24.19 & 29.95 & $-14.75$ & 14.3 / 39.8 & 1.29 / 7.943 \\
\bottomrule
\end{tabular}}
\end{table}

\begin{figure}[t]
\centering
\includegraphics[width=\textwidth]{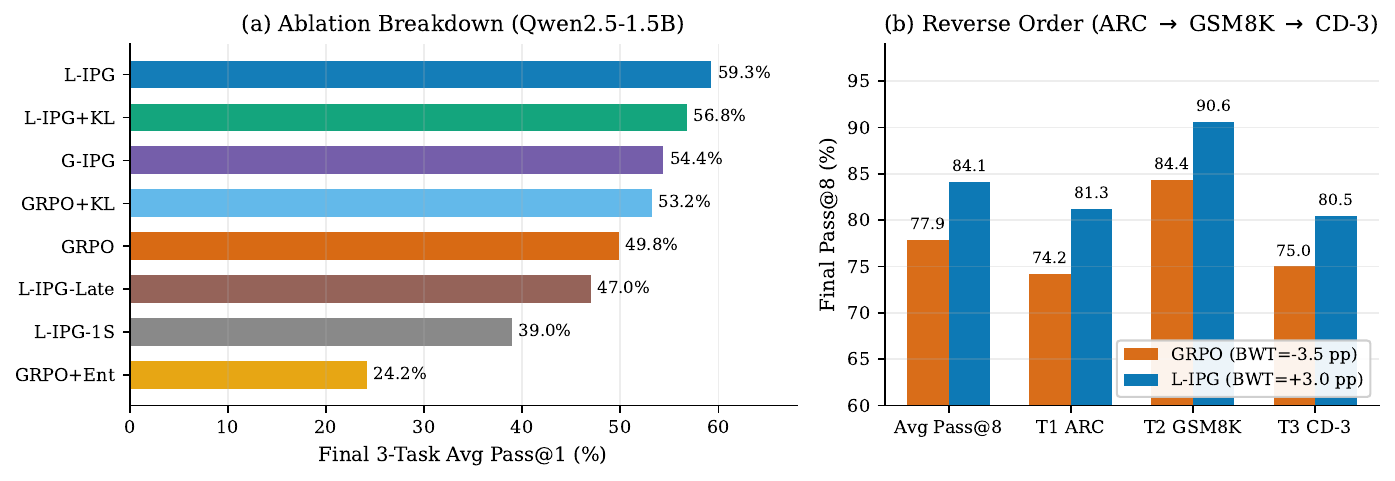}
\caption{\textbf{Ablations and reversed task order (\texttt{Qwen2.5-1.5B-Instruct}).} \textbf{(a)} Full 8-method ACC@1 comparison isolating layer-wise granularity, two-sidedness, and full-depth projection. \textbf{(b)} Under reverse task order (ARC $\to$ GSM8K $\to$ Countdown-3), \lipg{} outperforms \grpo{} on Pass@8 across every single task (+6.25~pp average) and flips BWT@1 from $-3.47$~pp to $+3.03$~pp.}
\label{fig:ablations}
\end{figure}

Table~\ref{tab:ablations} and Figure~\ref{fig:ablations}(a) isolate each design choice of \lipg{}:
\begin{itemize}
    \item \textbf{Layer-Wise vs.\ Global (\lipg{} vs.\ \gipg{}):} Global projection improves over \grpo{} ($54.39\%$ vs.\ $49.84\%$) and \grpokl{} ($53.19\%$), confirming the value of iso-entropy projection itself, but trails \lipg{} by \textbf{$4.88$~pp} (95\% CI $[+2.80, +7.03]$ for \lipg{} $-$ \gipg{}). As predicted by Theorem~\ref{thm:lipg}(4), \gipg{} allows ARC entropy to drift up to $1.36$ and underperforms on GSM8K ($57.4\%$ vs.\ $63.3\%$) and ARC ($72.0\%$ vs.\ $80.0\%$).
    \item \textbf{Two-Sided vs.\ One-Sided (\lipg{} vs.\ \lipgones{}):} Blocking only entropy decrease ($\langle d, e \rangle > 0$) leaves large entropy-inflating steps unchecked; by Task~3, \lipgones{} blows up to $H \approx 4.3$ on GSM8K/ARC and $3.93$ on MBPP, collapsing ACC@1 to $38.96\%$. Two-sided projection is essential to stabilize the iso-entropy manifold.
    \item \textbf{Full-Depth vs.\ Late-Half Only (\lipg{} vs.\ \lipglate{}):} Projecting only the late half of layers + final norm succeeds on Task~1 ($38.4\%$) but yields BWT@1 of $-18.65$~pp after Task~3 (Countdown-3 drops to $4.6\%$, ACC@1 $= 46.97\%$). Early-layer updates still induce representation shift that compounds across sequential tasks; projecting all layers closes this leak.
    \item \textbf{Complementarity with KL (\lipgkl{}):} Adding \lipg{} to \grpokl{} boosts ACC@1 by \textbf{+3.58~pp} ($[+1.63, +5.53]$), achieves the highest overall ACC@8 (\textbf{86.72\%}, including \textbf{89.1\%} on Countdown-3), and cuts OOD MBPP KL drift in half ($0.016$ vs.\ $0.032$).
\end{itemize}

\subsection{Reverse Task Order and High-LR Stress Test}
\label{sec:reverse}

\begin{table}[t]
\centering
\caption{\textbf{Reverse task order (ARC $\to$ GSM8K $\to$ Countdown-3) on \texttt{Qwen2.5-1.5B} and high-LR ($\eta=10^{-5}$) stress test on \texttt{Llama-3.2-3B}.} All evaluated variants are reported non-selectively. For MBPP $H$, bold denotes closest to Base ($0.56$ on \texttt{Qwen2.5-1.5B}, $0.62$ on \texttt{Llama-3.2-3B}).}
\label{tab:reverse}
\resizebox{\textwidth}{!}{%
\begin{tabular}{llccccccc}
\toprule
\textbf{Setting} & \textbf{Method} & \textbf{T1} & \textbf{T2} & \textbf{T3} & \textbf{ACC@1 / @8} & \textbf{BWT@1} & \textbf{MBPP} & \textbf{MBPP} \\
 & & \small{P@1 / P@8} & \small{P@1 / P@8} & \small{P@1 / P@8} & \small{(\%)} & \small{(pp)} & \small{P@1 / P@8} & \small{$H$ / KL} \\
\midrule
\texttt{Qwen2.5-1.5B} & \grpo{} & 72.2 / 74.2 & 58.3 / 84.4 & \textbf{57.7} / 75.0 & \textbf{62.73} / 77.86 & $-3.47$ & \textbf{41.9} / \textbf{67.2} & 0.34 / 0.023 \\
(Reverse Order) & \textbf{\lipg{}} & \textbf{77.2} / \textbf{81.3} & \textbf{63.4} / \textbf{90.6} & 34.2 / \textbf{80.5} & 58.24 / \textbf{84.11} & \textbf{+3.03} & 35.5 / 64.8 & \textbf{0.58} / \textbf{0.018} \\
\midrule
\texttt{Llama-3.2-3B} & \grpo{} & \textbf{45.2} / \textbf{46.1} & 39.9 / 70.3 & 73.7 / 78.1 & \textbf{52.96} / \textbf{64.84} & \textbf{$-$5.71} & 14.9 / 32.0 & \textbf{0.41} / 5.062 \\
(High-LR $10^{-5}$) & \grpokl{} & 20.7 / 21.9 & \textbf{53.3} / \textbf{82.8} & 72.7 / 83.6 & 48.89 / 62.76 & $-13.43$ & 29.3 / 63.3 & 2.54 / 0.939 \\
 & \textbf{\lipg{}} & 16.9 / 23.4 & 13.9 / 29.7 & \textbf{75.0} / 75.8 & 35.25 / 42.97 & $-23.78$ & \textbf{32.4} / \textbf{65.6} & 0.39 / 0.408 \\
 & \textbf{\lipgkl{}} & 22.0 / 36.7 & 16.4 / 56.3 & 69.1 / \textbf{85.2} & 35.84 / 59.38 & $-10.50$ & 27.1 / 60.9 & 0.78 / \textbf{0.189} \\
\bottomrule
\end{tabular}}
\end{table}

To probe boundary conditions transparently, Table~\ref{tab:reverse} reports two additional regimes:
\begin{enumerate}
    \item \textbf{Reverse Task Order (ARC $\to$ GSM8K $\to$ Countdown-3, Figure~\ref{fig:ablations}b):} Under \grpo{}, ARC entropy reaches $H=0.15$ after Task~1 and $H=0.11$ after Task~3. Both earlier tasks show forgetting (ARC $75.2 \to 72.2\%$, GSM8K $62.2 \to 58.3\%$; BWT@1 $= -3.47$~pp) and lower final Pass@8 than \lipg{} on every task (ACC@8 $= 77.86\%$). In contrast, \lipg{} achieves \textbf{+3.03~pp} positive BWT@1 (paired gain \textbf{+6.49~pp}, 95\% CI $[+3.22, +10.06]$), retains +5.0~pp higher ARC and +5.1~pp higher GSM8K Pass@1, and wins Pass@8 on all three tasks (\textbf{84.11\%} vs.\ $77.86\%$, \textbf{+6.25~pp}, $[+2.60, +10.16]$). On the final task, \grpo{} reaches $H\approx 0.115$ and attains higher single-sample Pass@1 on T3 ($57.7\%$ vs.\ $34.2\%$) and edges \lipg{} on MBPP Pass@1/Pass@8 ($41.9\%/67.2\%$ vs.\ $35.5\%/64.8\%$), while scoring lower on T3 Pass@8 ($75.0\%$ vs.\ $80.5\%$), T1/T2 retention, and OOD entropy stability ($H=0.34$ vs.\ $0.58$).
    \item \textbf{High-LR Stress Regime ($\eta = 10^{-5}$ on full-parameter \texttt{Llama-3.2-3B}):} At $3.3\times$ the appropriate 3B learning rate, all full-parameter RLVR methods destabilize on GSM8K (even unconstrained \grpo{} regresses from $66.8\%$ base to $50.4\%$ after T2 and $39.9\%$ after T3 with final $\KL = 4.81$ on GSM8K and $6.09$ on ARC). \lipg{}'s larger in-distribution degradation at $\eta=10^{-5}$ is consistent with the limits of a first-order approximation, although this experiment cannot isolate the cause. Notably, even in this unstable regime, \lipg{} cuts unseen OOD MBPP KL drift by \textbf{12.4$\times$} ($0.408$ vs.\ $5.062$) and preserves MBPP Pass@1/Pass@8 at $32.4\%/65.6\%$ vs.\ \grpo{}'s catastrophic collapse to $14.9\%/32.0\%$, while \lipgkl{} cuts OOD KL drift by $26.8\times$ ($0.189$). Once $\eta$ is properly scaled to $3\times 10^{-6}$ (Table~\ref{tab:main}), \lipg{} outperforms all baselines on 3-task ACC@1, ACC@8, Task-1 retention, and unseen MBPP Pass@1 and KL drift.
\end{enumerate}

\section{Limitations and Conclusion}
\label{sec:conclusion}

\paragraph{Limitations.}
First, \lipg{} requires an extra backward pass per update for $e_t$ and avoids the task-boundary reference used by \grpokl{}. Across the three main forward comparisons, elapsed run time was $4$--$39\%$ higher than \grpo{} (mean $24\%$). This includes evaluation and differences in skipped updates. Second, our projection is applied in the Euclidean parameter metric prior to AdamW's diagonal second-moment preconditioning; extending \lipg{} to the AdamW-preconditioned metric $\langle d_t, v_t^{-1/2} e_t \rangle = 0$ is a promising direction for future work. Third, each continual RLVR configuration was executed with a single training seed (with statistical uncertainty quantified via $B=10{,}000$ paired prompt-level bootstrap CIs across $1{,}024$ evaluation generations per task); multi-seed training replication, scaling to 7B--32B continual RLVR runs, and longer 5--10 task streams remain important future work.

\paragraph{Conclusion.}
We identified a depth-amplified, domain-invariant mode-sharpening cone in transformer entropy gradients, grounded it in the Radial Logit-Variance Law, and showed how it drives first-order cross-task entropy spillover during continual RLVR. Our algorithm, \textbf{Layer-Wise Isothermal Policy Gradients (\lipg{})}, projects each layer's policy gradient onto the iso-entropy tangent space, achieving $+5.24$ to $+9.77$~pp gains in 3-task continual self-improvement over standard \grpo{} and $+6.09$ to $+8.46$~pp over KL-regularized \grpo{} across three models and two architecture families without replay or a task-boundary reference in the training loss.

\bibliographystyle{plainnat}
\bibliography{references}

\appendix

\section{Complete Mathematical Proofs}
\label{app:proofs}

\subsection{Proof of Theorem~\ref{thm:radial} (Radial Logit-Variance Law)}
\begin{proof}
Let $z \in \R^{|\mathcal{V}|}$ be a fixed logit vector and $\pi_\alpha(v) = \exp(\alpha z_v) / Z(\alpha)$ where $Z(\alpha) = \sum_{u \in \mathcal{V}} \exp(\alpha z_u)$. The log-partition function satisfies $\frac{d}{d\alpha} \log Z(\alpha) = \E_{v \sim \pi_\alpha}[z_v] =: \mu_\alpha$ and $\frac{d^2}{d\alpha^2} \log Z(\alpha) = \Var_{v \sim \pi_\alpha}(z_v)$. Expressing the Shannon entropy in terms of $\log Z(\alpha)$ gives
\[
    H(\pi_\alpha)
    = -\sum_{v \in \mathcal{V}} \pi_\alpha(v) \big(\alpha z_v - \log Z(\alpha)\big)
    = \log Z(\alpha) - \alpha \mu_\alpha.
\]
Differentiating with respect to $\alpha$:
\[
    \frac{\partial H(\pi_\alpha)}{\partial \alpha}
    = \frac{d}{d\alpha}\log Z(\alpha) - \mu_\alpha - \alpha \frac{d\mu_\alpha}{d\alpha}
    = \mu_\alpha - \mu_\alpha - \alpha \Var_{v \sim \pi_\alpha}(z_v)
    = -\alpha \Var_{v \sim \pi_\alpha}(z_v).
\]
Evaluating at $\alpha = 1$ yields $\left.\frac{\partial H(\pi_\alpha)}{\partial \alpha}\right|_{\alpha=1} = -\Var_{v \sim \pi_1}(z_v) \le 0$, with equality if and only if $z_v$ is constant on $\mathrm{supp}(\pi_1)$ (i.e., $\pi_1$ is uniform). In a pre-norm transformer with bias-free unembedding head $z = W_U (\mathrm{RMSNorm}(h) \odot w_{\mathrm{norm}})$, scaling $w_{\mathrm{norm}} \mapsto \alpha w_{\mathrm{norm}}$ scales $z \mapsto \alpha z$ identically for every token and every domain while keeping the fixed prefix distribution $\pi_{\theta_t}$ unchanged. By the chain rule applied to the fixed-prefix conditional entropy $\bar{H}_{\mathcal{T}}(\theta \mid \theta_t)$ at $\theta = \theta_t$,
\[
    \langle w_{\mathrm{norm}}, e_{\mathcal{T}}^{\mathrm{norm}} \rangle
    = \left.\frac{\partial \bar{H}_{\mathcal{T}}(\alpha w_{\mathrm{norm}} \mid \theta_t)}{\partial \alpha}\right|_{\alpha=1}
    = -\E_{x \sim \mathcal{T},\, y \sim \pi_{\theta_t}}\!\left[\frac{1}{|y|}\sum_{s=1}^{|y|} \Var_{v \sim \pi_1}(z_{s,v})\right] < 0,
\]
showing that for every non-degenerate domain $\mathcal{T}$, the projection of $e_{\mathcal{T}}^{\mathrm{norm}}$ onto the radial unit vector $\hat{w} = w_{\mathrm{norm}} / \|w_{\mathrm{norm}}\|_2$ is strictly negative. Hence all domains share the open half-space $\{u : \langle u, -\hat{w} \rangle > 0\}$, forming a domain-invariant mode-sharpening cone.
\end{proof}

\subsection{Proof of Theorem~\ref{thm:spillover} (Cross-Task First-Order Entropy-Spillover Law)}
\begin{proof}
By Taylor's theorem for the $C^2$-smooth conditional functional $\bar{H}_{\mathcal{T}_j}(\cdot \mid \theta_t)$ around $\theta_t$ with step $\Delta\theta = -\eta d_k$:
\[
    \Delta \bar{H}_{\mathcal{T}_j}
    = \bar{H}_{\mathcal{T}_j}(\theta_t - \eta d_k \mid \theta_t) - \bar{H}_{\mathcal{T}_j}(\theta_t \mid \theta_t)
    = -\eta \langle d_k, e_j \rangle + O(\eta^2)
    = -\eta \sum_{\ell=1}^M \langle d_k^{(\ell)}, e_j^{(\ell)} \rangle + O(\eta^2).
\]
For each layer group $\ell \in \mathcal{L}_+$ (where $\|e_k^{(\ell)}\|_2 > 0$), decompose $e_j^{(\ell)}$ orthogonally along $e_k^{(\ell)}$:
\[
    e_j^{(\ell)} = \frac{\langle e_j^{(\ell)}, e_k^{(\ell)} \rangle}{\|e_k^{(\ell)}\|_2^2}\, e_k^{(\ell)} + e_{j\perp k}^{(\ell)}
    = \rho_{jk}^{(\ell)} \frac{\|e_j^{(\ell)}\|_2}{\|e_k^{(\ell)}\|_2}\, e_k^{(\ell)} + e_{j\perp k}^{(\ell)},
\]
where $\langle e_{j\perp k}^{(\ell)}, e_k^{(\ell)} \rangle = 0$ and $\rho_{jk}^{(\ell)}$ follows the convention in Theorem~\ref{thm:spillover}. Substituting this decomposition into the sum over $\mathcal{L}_+$ and keeping $\ell \notin \mathcal{L}_+$ separate yields \eqref{eq:spillover}. For any layer $\ell \in \mathcal{L}_+$ where $\rho_{jk}^{(\ell)} > 0$ and standard RLVR decreases task-$\mathcal{T}_k$ conditional entropy ($\langle d_k^{(\ell)}, e_k^{(\ell)} \rangle > 0$), the shared-cone term $-\eta \rho_{jk}^{(\ell)} \frac{\|e_j^{(\ell)}\|_2}{\|e_k^{(\ell)}\|_2} \langle d_k^{(\ell)}, e_k^{(\ell)} \rangle$ is strictly negative.
\end{proof}

\subsection{Proof of Theorem~\ref{thm:lipg} (Properties of \lipg{})}
\begin{proof}
For each layer group $\ell \in \mathcal{L}_+$ (where $\|e_t^{(\ell)}\|_2 > 0$), define the orthogonal projector $P_\ell^\perp = I - \hat{e}_t^{(\ell)} (\hat{e}_t^{(\ell)})^\top$ where $\hat{e}_t^{(\ell)} = e_t^{(\ell)} / \|e_t^{(\ell)}\|_2$; for $\ell \notin \mathcal{L}_+$, $P_\ell^\perp = I$. By \eqref{eq:lipg} (with $\epsilon \to 0^+$), $d_t^{(\ell),\,\text{\lipg{}}} = P_\ell^\perp d_t^{(\ell)}$.
\begin{enumerate}
    \item \emph{Conditional isothermal invariance:} Since $P_\ell^\perp e_t^{(\ell)} = 0$ for every $\ell \in \mathcal{L}_+$ and $e_t^{(\ell)} = 0$ for $\ell \notin \mathcal{L}_+$,
    \[
        \langle d_t^{\text{\lipg{}}}, e_t \rangle = \sum_{\ell=1}^M \langle P_\ell^\perp d_t^{(\ell)}, e_t^{(\ell)} \rangle = 0,
    \]
    so by Taylor expansion $\Delta \bar{H}_{\mathcal{T}_k} = -\eta \langle d_t^{\text{\lipg{}}}, e_t \rangle + O(\eta^2) = O(\eta^2)$.
    \item \emph{First-order descent on empirical policy-gradient loss:} Because $P_\ell^\perp$ is symmetric and idempotent ($(P_\ell^\perp)^2 = P_\ell^\perp$),
    \begin{align*}
        \langle d_t^{\text{\lipg{}}}, d_t \rangle
        &= \sum_{\ell=1}^M \|P_\ell^\perp d_t^{(\ell)}\|_2^2
         = \sum_{\ell \in \mathcal{L}_+} \left(\|d_t^{(\ell)}\|_2^2 - \langle d_t^{(\ell)}, \hat{e}_t^{(\ell)} \rangle^2\right)
           + \sum_{\ell \notin \mathcal{L}_+} \|d_t^{(\ell)}\|_2^2 \\
        &= \sum_{\ell \in \mathcal{L}_+} \|d_t^{(\ell)}\|_2^2 \sin^2 \phi_\ell + \sum_{\ell \notin \mathcal{L}_+} \|d_t^{(\ell)}\|_2^2 \ge 0.
    \end{align*}
    Thus $-\eta d_t^{\text{\lipg{}}}$ is a first-order descent direction for $\mathcal{L}_{\mathrm{PG}}$ whenever $\sin\phi_\ell > 0$ at some layer $\ell \in \mathcal{L}_+$ or $d_t^{(\ell)} \ne 0$ for some $\ell \notin \mathcal{L}_+$.
    \item \emph{Scale equivariance:} Linearity of $P_\ell^\perp$ gives $P_\ell^\perp (c d_t^{(\ell)}) = c\, P_\ell^\perp d_t^{(\ell)}$ for all $c > 0$.
    \item \emph{Strict decoupling over global projection:} Under \lipg{}, $\langle d_t^{(\ell),\,\text{\lipg{}}}, e_t^{(\ell)} \rangle = 0$ for every $\ell \in \mathcal{L}_+$, so the shared-cone sum in \eqref{eq:spillover} is identically $0$ for arbitrary depth-dependent weights $w_\ell := \rho_{jk}^{(\ell)} \|e_j^{(\ell)}\|_2 / \|e_t^{(\ell)}\|_2$. Under global projection \gipg{}, $d_t^{\text{\gipg{}}} = d_t - \frac{\langle d_t, e_t \rangle}{\|e_t\|_2^2} e_t$ satisfies only $\sum_{\ell \in \mathcal{L}_+} \langle d_t^{(\ell),\,\text{\gipg{}}}, e_t^{(\ell)} \rangle = 0$. Whenever $w_\ell$ is non-constant across $\ell \in \mathcal{L}_+$, $\sum_{\ell \in \mathcal{L}_+} w_\ell \langle d_t^{(\ell),\,\text{\gipg{}}}, e_t^{(\ell)} \rangle \ne 0$ generically. \qedhere
\end{enumerate}
\end{proof}

\section{Extended Experimental Details and Reproducibility}
\label{app:repro}

\paragraph{Hardware and Software.}
All experiments were executed on a single 4$\times$NVIDIA GB300 node (284~GB HBM3e per GPU, CUDA~13.0, PyTorch~2.9.1, Transformers~5.3.0, Datasets~4.8.4) using BF16 precision and gradient checkpointing. No external replay buffers or proprietary APIs were used; all models and benchmarks are public on HuggingFace (\texttt{Qwen/Qwen2.5-1.5B-Instruct}, \texttt{Qwen/Qwen2.5-3B-Instruct}, \texttt{Qwen/Qwen2.5-7B-Instruct}, \texttt{unsloth/Llama-3.2-3B-Instruct}, \texttt{openai/gsm8k}, \texttt{allenai/ai2\_arc}, and \texttt{google-research-datasets/mbpp}).

\paragraph{Implementation and protocol.}
Experiment~1 averages token entropy within each rollout and then across rollouts as in \eqref{eq:ent_grad}. During training, Experiment~2 averages over all valid generated tokens in the batch, weighting each rollout by its valid length. The fixed-prefix projection argument applies to either weighting with fixed masks. Generation uses attention masks for left padding. Rescoring uses the padded token IDs without a separate attention mask. Entropy and KL evaluation use the first of eight samples per prompt. All runs keep a frozen base model for KL measurement. Only KL-regularized training uses a separate task-boundary reference.

Each task uses 400 prompts in 50 batches of eight. The optimizer skips batches in which all advantages are zero. Across 20 runs, 250 of 3,000 batches were skipped, giving 101--150 updates per run. The repository reports counts by run and task. Each setting uses one training seed, so the intervals quantify variation across evaluation prompts.

\paragraph{Manuscript preparation.}
Generative AI tools assisted with language editing, typesetting and consistency checks against the archived results for this version.

\paragraph{Complete Paired Bootstrap Confidence Intervals.}
Table~\ref{tab:boot} summarizes all 14 paired prompt-level stratified bootstrap comparisons ($B = 10{,}000$, seed \texttt{20261212}) reported in the main text. All 14 reported intervals exclude zero. No adjustment for multiple comparisons was applied.

\begin{table}[!htbp]
\centering
\caption{\textbf{Paired prompt-level bootstrap 95\% confidence intervals ($B=10{,}000$).} All differences are in percentage points (pp).}
\label{tab:boot}
\small
\begin{tabular}{llcc}
\toprule
\textbf{Model / Setting} & \textbf{Comparison (Metric)} & \textbf{Diff (pp)} & \textbf{95\% CI (pp)} \\
\midrule
\texttt{Qwen2.5-1.5B} & \lipg{} vs.\ \grpo{} (ACC@1) & $+9.44$ & $[+7.19, +11.75]$ \\
\texttt{Qwen2.5-1.5B} & \lipg{} vs.\ \grpo{} (ACC@8) & $+10.94$ & $[+7.29, +14.58]$ \\
\texttt{Qwen2.5-1.5B} & \lipg{} vs.\ \grpo{} (BWT@1) & $+10.21$ & $[+6.93, +13.53]$ \\
\texttt{Qwen2.5-1.5B} & \lipg{} vs.\ \grpokl{} (ACC@1) & $+6.09$ & $[+3.45, +8.72]$ \\
\texttt{Qwen2.5-1.5B} & \lipgkl{} vs.\ \grpokl{} (ACC@1) & $+3.58$ & $[+1.63, +5.53]$ \\
\texttt{Qwen2.5-1.5B} & \lipg{} vs.\ \gipg{} (ACC@1) & $+4.88$ & $[+2.80, +7.03]$ \\
\texttt{Qwen2.5-3B}   & \lipg{} vs.\ \grpo{} (ACC@1) & $+9.77$ & $[+7.03, +12.50]$ \\
\texttt{Qwen2.5-3B}   & \lipg{} vs.\ \grpokl{} (ACC@1) & $+8.46$ & $[+6.32, +10.61]$ \\
\texttt{Qwen2.5-3B}   & \lipg{} vs.\ \grpokl{} (ACC@8) & $+8.59$ & $[+4.69, +12.50]$ \\
\texttt{Llama-3.2-3B} & \lipg{} vs.\ \grpo{} (ACC@1) & $+5.24$ & $[+3.29, +7.26]$ \\
\texttt{Llama-3.2-3B} & \lipg{} vs.\ \grpokl{} (ACC@1) & $+6.18$ & $[+4.30, +8.04]$ \\
\texttt{Llama-3.2-3B} & \lipg{} vs.\ \grpokl{} (ACC@8) & $+4.95$ & $[+1.82, +8.07]$ \\
\texttt{Qwen2.5-1.5B} (Rev.) & \lipg{} vs.\ \grpo{} (BWT@1) & $+6.49$ & $[+3.22, +10.06]$ \\
\texttt{Qwen2.5-1.5B} (Rev.) & \lipg{} vs.\ \grpo{} (ACC@8) & $+6.25$ & $[+2.60, +10.16]$ \\
\bottomrule
\end{tabular}
\end{table}

\end{document}